\documentclass[11pt]{article}
\usepackage[margin=1in]{geometry}
\usepackage{amsmath,amssymb}
\usepackage{booktabs}
\usepackage{graphicx}
\usepackage{xcolor}
\usepackage[numbers]{natbib}
\usepackage[colorlinks=true,linkcolor=blue!50!black,citecolor=blue!50!black,urlcolor=blue!50!black]{hyperref}

\newcommand{\res}{R}
\title{How Many Failures Make a Problem Hard?\\
Sampling-Aware Filter-by-Failure Benchmark Construction}
\author{Abhishek Anand\\Meta\\\texttt{abhianand@meta.com}}
\date{}

\begin{document}
\maketitle

\begin{abstract}
A common way to build a hard benchmark is to keep only problems a reference model fails. When the model samples its answers, one failure is weak evidence: on four open-weight models and up to 2,400
integer-key math problems, at 4k--8k token budgets where most failures are truncations, the reference model's
accuracy on the kept set with fresh attempts, which we call the \emph{residual accuracy}, is still 15--24\% on mixed
pools (34\% for one model on MATH-500 alone), and four failed attempts leave 4--5\% (10\%). Filtering below the
evaluation token budget raises it: after one failed attempt at 4k tokens, the two thinking models score 41--45\% at 8k.
After $n$ failed attempts the residual accuracy is the discrete hazard of the pass@$k$ curve, so it can be estimated by a ratio of unbiased
pass@$k$ estimates or a zero-inflated Beta-binomial (ZIBB) fit; on fresh attempts from a new seed (three models) the
formula-free estimates are within 0.006 of the measured values, though lower at most $n$ for two of them. With matched settings,
four to five failed attempts reach 5\% on our mixed pools at the main token budgets as point estimates (four to eight if
the upper end of a nominal 95\% interval must be at most 5\%); at 32k tokens (16k for one; two seeds each) the point
estimates are six to seven, a rule rise clear for one of three models. The rules cover only the reference model and
the pools they were estimated on. The effect persists with thinking disabled and for a 32B model (both at 4k), at
temperature 1.0 and at 16k--32k tokens, where it is clearly larger after one failure for two of three models. Smaller targets depend on problems with small but nonzero solve rates, which 8--16 attempts cannot
resolve; with 128 attempts on the rarely solved problems, partly model-based hybrid estimates of the 1\% rule have
nominal 95\% intervals (coverage unchecked) that include the ZIBB's extrapolation.
\end{abstract}

\section{Introduction}

Benchmarks lose their usefulness as models improve. One response is to build evaluation sets
adversarially, keeping candidate items that a model gets wrong
\citep{zellers2018swag,lebras2020aflite,nie2020anli}. Recent benchmarks apply the same idea to
frontier models: SimpleQA keeps questions for which at least one of four completions from
OpenAI models is incorrect \citep{wei2024simpleqa}; Humanity's Last Exam tests
candidate questions against several frontier models and rejects those they answer correctly \citep{phan2025hle};
and MathArena Apex keeps competition problems that no attempt solves when each is tested four times with a set of four frontier models
(the post does not say whether the four attempts are per model) \citep{matharena2025apex}. When a filter requires every attempt to fail,
the reference models' score on the kept set is zero at construction time.

Modern models answer by sampling. A problem that a model solves 40\% of the time fails a single
attempt 60\% of the time, so a single-attempt filter usually keeps it. When the kept set is
evaluated again with fresh attempts, such problems are solved at their usual rate, and the
reference model's score rises above zero. This is selection followed by regression to the mean
\citep{efron2011tweedie}. Benchmark authors report it: HLE attributes the low but
non-zero accuracy of models on its questions to ``inherent noise in model inference'':
``models can inconsistently guess the right answer or guess worse than random chance for multiple-choice questions'' \citep{phan2025hle}; MathArena Apex reports that some
selected problems were solved when re-evaluated with 16 attempts per model
\citep{matharena2025apex}. If later scores are compared with the construction-time score, part of the apparent improvement is this rebound.

\begin{figure}[t]
\centering
\includegraphics[width=0.62\linewidth]{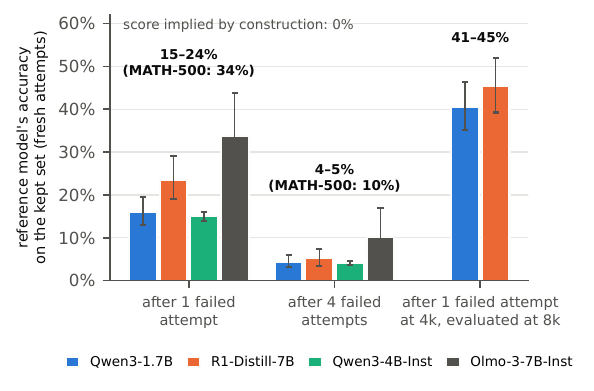}
\caption{Filtering by failure keeps problems the reference model can still solve. Accuracy of the
reference model on the kept set, on fresh attempts, after its $n$ filter attempts all failed
(formula-free estimates; Table~\ref{tab:matched}), and when the filter runs at a 4k-token budget
but evaluation at 8k (Section~\ref{sec:budget}); 95\% bootstrap intervals over problems (10,000 resamples).
Olmo-3-7B-Inst is evaluated on MATH-500 only, which it mostly solves.}
\label{fig:teaser}
\end{figure}

This paper treats the effect as a design question for benchmark builders: how large is it, what
does it depend on, and how many failed attempts should a filter require? Our contributions are:
\begin{enumerate}
  \item We define the residual accuracy $\res(n)$, note that it is the discrete hazard of the pass@$k$ curve, and
  estimate it with existing pass@$k$ estimators \citep{chen2021codex} and Beta-family models of solve rates
  \citep{kazdan2025passk,schaeffer2025monkeys} (Section~\ref{sec:method}).
  \item We measure it on four open-weight models and two problem pools (one model only on a 300-problem, all-MATH-500 prefix of the larger), with a fifth, 32B model as a check, and show
  that it depends strongly on the pool and on the token budget: filtering at a smaller token budget than the evaluation
  token budget leaves far more of the kept set solvable than sampling noise alone does (for the two thinking models, 41--45\% against 16--24\% after one
  failed attempt; Sections~\ref{sec:matched}, \ref{sec:pool} and~\ref{sec:budget}).
  \item We check the estimators in simulation, use fresh attempts from a new seed to check that the stored attempts
  behave like new ones, test the findings with thinking disabled, at a higher temperature and at a model card's settings, at 16k--32k tokens and on a 32B model, and show where extrapolation to small targets fails and
  how to measure them instead, with 128 attempts per problem on the rarely solved problems (Sections~\ref{sec:sim},
  \ref{sec:design} and~\ref{sec:robust}).
  \item We turn the results into a design rule for moderate targets and a reporting checklist
  (Section~\ref{sec:recs}).
\end{enumerate}

\begin{center}
\fbox{\begin{minipage}{0.95\linewidth}
\textbf{For benchmark builders.} On our pools and token budgets (exploratory rules, read off our data after the fact):
\begin{itemize}\setlength{\itemsep}{1pt}
\item \emph{One failure is weak evidence.} One failed attempt leaves the reference model 15--24\% accuracy on the kept
set on our mixed pools and 34\% for Olmo-3-7B-Inst on a MATH-500-only pool (Figure~\ref{fig:teaser}).
\item \emph{Require several failures, and estimate the number on your own pool.} On our mixed pools, four to five failed attempts reached
about 5\% at each model's main token budget as a point estimate (four to seven, eight in one new-seed run, if the upper end
of the nominal 95\% interval must be at most 5\%); at 32k tokens (16k for Qwen3-4B-Inst), where few failures are truncations, the point estimates were six
to seven with two seeds pooled, a rise clear for one of three models, and the stricter rule was eight to ten with 32
attempts per problem (16 for one model), more from a single 16-attempt run. Rules should not be transferred to a
differently composed pool: composition here moves Qwen3-1.7B's 5\% rule from one attempt on
its AIME problems to seven on its MATH-500 problems (point estimates on subsets).
\item \emph{Filter at the evaluation token budget.} After one failed attempt at 4k tokens, the two thinking models score
41--45\% at 8k. Matching temperature and prompt is a precaution (a temperature mismatch barely mattered for the one model tested; we used a single prompt).
\item \emph{Measure targets beyond what your attempts per problem cover} with many attempts on the problems with no or few successes in a pilot instead of extrapolating.
\item \emph{Report the reference model's accuracy on the kept set with fresh attempts}, not the 0\% implied by
construction (Table~\ref{tab:checklist}).
\end{itemize}
The rules target the expected residual accuracy of the filter model only, a ratio of expected counts
(so larger kept sets weigh more; Section~\ref{sec:method}). Neither rule is a calibrated guarantee (in simulation the
point rule chose too few attempts in 12--27\% of 281-problem pilots), and other models can score much higher on the
kept set (R1-Distill-7B: 0.254 on Qwen3-1.7B's four-failure set).
\end{minipage}}
\end{center}

\section{Setup and estimators}
\label{sec:method}

Each candidate problem $i$ has a solve rate $p_i$: the probability that one sampled attempt by
the reference model, under fixed decoding settings, prompt, token budget, inference software (with its
batching and numerics) and answer parser, gives the correct answer. A truncated or unparsable attempt counts as a failure, as it does in a filter. The
filter draws $n$ attempts per problem and keeps the problem if all of them fail. Across the
candidate pool, $p$ has a distribution $G$.

\paragraph{Residual accuracy.} For a candidate drawn at random from the population and kept by the
filter, the probability that a fresh attempt by the reference model solves it is
\begin{equation}
  \res(n) \;=\; \frac{\mathbb{E}_G\!\left[p\,(1-p)^n\right]}{\mathbb{E}_G\!\left[(1-p)^n\right]}
  \;=\; \frac{\mathrm{pass@}(n{+}1) - \mathrm{pass@}n}{1 - \mathrm{pass@}n},
  \label{eq:res}
\end{equation}
where $\mathrm{pass@}k = 1 - \mathbb{E}_G[(1-p)^k]$ is the expected probability that at least one
of $k$ attempts succeeds; the second form uses $p(1-p)^n = (1-p)^n - (1-p)^{n+1}$. So $\res(n)$
is the discrete hazard of the pass@$k$ curve: the chance that attempt $n+1$ succeeds given that
the first $n$ failed. It is nonincreasing in $n$ (strictly decreasing unless the kept problems all share one $p$): $\res(n+1) - \res(n) = -\mathrm{Var}_n(p)/(1-\res(n))$, where
$\mathrm{Var}_n$ is the variance of $p$ among problems kept after $n$ failures. This is the discrete
analogue of the decreasing failure rate of mixtures of exponential lifetimes \citep{proschan1963dfr} and of the decreasing hazard of the beta-geometric distribution \citep{weinberg1986betageometric}:
each failure removes relatively more of the easier problems. Any estimate of the pass@$k$ curve gives $\res(n)$. For a
finite pool, $\res(n)$ is the ratio of the expected number of kept problems solved on a fresh attempt
to the expected number kept; the expected accuracy of a single constructed benchmark averages each
possible kept set's accuracy by its probability, which can differ when kept-set sizes vary (for
$p = (0, 0.5)$ and $n=1$, $1/6$ against $1/8$). We report $\res(n)$. Appendix~\ref{app:ustat} compares the two on our stored attempts.

\paragraph{Formula-free estimate.} With $K$ attempts and $s_i$ successes on problem $i$, the
classical unbiased estimate of $p_i^{\,j}(1-p_i)^n$ for $j+n \le K$
\citep{lehmann1998tpe} is
\begin{equation}
  \hat{u}_{j,n}(s_i) = \frac{\binom{s_i}{j}\binom{K-s_i}{n}}{\binom{K}{j+n}\binom{j+n}{j}};
\end{equation}
$1-\hat{u}_{0,n}$ is the unbiased pass@$n$ estimator of \citet{chen2021codex}, and
$\hat{u}_{j,0}$ is the pass$^k$ estimator of \citet{yao2024taubench}. We estimate
$\hat{\res}(n) = \sum_i \hat{u}_{1,n}(s_i) / \sum_i \hat{u}_{0,n}(s_i)$ for $n \le K-1$, a ratio of
unbiased sums, consistent as the number of independent problems grows (by the law of large numbers) but not exactly
unbiased, and defined when its denominator is
positive (some problem has at least $n$ failures). Its unbiased components, and the bootstrap
intervals we report, assume that a problem's attempts are independent given $p_i$ and that
problems are independent of one another; Section~\ref{sec:data} describes where our sampling
departs from this (shared random streams, an outcome-dependent pool size), and we read the
intervals as nominal. It is also exactly what one gets by
splitting each problem's attempts into $n$ filter and $K-n$ held-out attempts in every possible
way and dividing the held-out accuracy summed over kept problems and over splits by the number kept
summed over splits (Appendix~\ref{app:ustat}). Replaying a filter on stored attempts is therefore not an independent
check of this estimate; we check it by simulation instead, and use fresh attempts from a new seed
to check that the stored attempts behave like new ones (Section~\ref{sec:sim}). The population
$\res(n)$ decreases in $n$, but the estimate need not; all four of our main estimated curves decrease
over $n \le K-1$, so each target is crossed once; for the other runs we take the first $n$ at which the estimate
reaches the target (one long token-budget run is flat near 0.036 from $n=10$ and never reaches 2\%).

\paragraph{Parametric estimates.} If $p \sim \mathrm{Beta}(a,b)$, then $\res(n) = a/(a+b+n)$,
which decays as $1/n$; Beta-binomial models of this kind are used to predict pass@$k$ scaling
\citep{kazdan2025passk,schaeffer2025monkeys,tironi2026fewtrials}. Pools also contain problems a
model essentially never solves within its token budget, so we also fit a zero-inflated Beta-binomial
(ZIBB): a share $\pi_0$ of problems has $p=0$ and the rest follow $\mathrm{Beta}(a,b)$, giving
\begin{equation}
  \res(n) = \frac{(1-\pi_0)\,B(a+1,\,b+n)/B(a,b)}{\pi_0 + (1-\pi_0)\,B(a,\,b+n)/B(a,b)},
\end{equation}
with $(\pi_0,a,b)$ fitted by maximum likelihood to the success counts. Unlike the formula-free
estimate, the fits extrapolate beyond $n = K-1$. Such extrapolation is not determined by the data:
$K$ attempts per problem identify only the first $K$ moments of $G$
\citep{tian2017populations,vinayak2019mle}, and $\res(n)$ for $n \ge K$ depends on the rest, in
particular on whether the hardest problems have $p$ exactly zero or merely small
(Section~\ref{sec:design}). An analogous limit appears in predicting the number of unseen species from a sample, where extrapolating to more than
about $\log m$ times the sample size $m$ is not possible without further assumptions \citep{goodtoulmin1956,orlitsky2016unseen}.

\section{Data}
\label{sec:data}

All answer keys are parsed as integers (after removing commas, as for model answers below), and an attempt counts as
correct when its parsed answer equals the key exactly. One MATH-500 key, the list ``$-2,1$'', is thereby parsed as $-21$, as is a model answer ``$-2,1$'' (or the integer $-21$), so the
ordered list scores as correct and the reversed list as wrong;
it is in the Qwen3-4B-Inst and Olmo-3-7B-Inst pools, and dropping it changes $\res(4)$ by less than 0.001 for
Qwen3-4B-Inst and from 0.101 to 0.096 for Olmo-3-7B-Inst, with no rule changing.
\begin{itemize}
  \item Qwen3-1.7B (thinking mode) \citep{yang2025qwen3} and DeepSeek-R1-Distill-Qwen-7B
  \citep{deepseek2025r1}: 281 problems (MATH-500 \citep{hendrycks2021math,lightman2023verify}
  levels 3--5 with integer answers, AIME 2025, and AIME 2026 from MathArena
  \citep{balunovic2025matharena}: 221, 30 and 30 problems respectively), $K=16$ attempts per
  problem, 8,192-token budget.
  \item Qwen3-4B-Instruct-2507 (``Qwen3-4B-Inst''): 2,400 problems, $K=8$, 4,096 tokens. The
  pool is all 313 integer-answer MATH-500 problems, shuffled with Python's \texttt{random.Random(0)},
  followed by the first 2,087 problems of DAPO-Math-17k \citep{yu2025dapo} after removing the fixed
  instruction text it adds before and after each problem, deduplicating by exact text and shuffling with \texttt{random.Random(1)}. Problems were processed in
  rounds of 300, stopping after the first round at which at least 200 problems each had both between one and seven
  correct attempts and at least one finished wrong integer answer (a criterion of an unrelated
  experiment); this happened after eight rounds (182 such problems after seven, 209 after eight). The pool is a prefix of a fixed random order, but
  its length depended on the outcomes; our intervals are nominal problem-bootstrap intervals, which treat the
  problems as a sample from a population of similar problems, do not account for this stopping rule, and were not
  checked for calibration under it. The estimates are stable across the prefixes we observed once DAPO problems enter (every prefix of 900 problems or
  more), though not for the first 300 problems (all MATH-500) or the first 600 (about half MATH-500) (Appendix~\ref{app:streams}).
  \item Olmo-3-7B-Instruct \citep{olmo2025olmo3}: the first 300 problems of the same order (all
  MATH-500), $K=8$, 4,096 tokens, from an earlier run of the same pipeline, which
  was stopped during its second round for reasons unrelated to these results; only its first
  round is complete.
\end{itemize}
All stored runs use one prompt, ``Solve the following problem. Put the final answer in \verb|\boxed{}|.'' followed by a blank line and the problem, in each model's chat template; temperature 0.6
with no top-$p$ or top-$k$, and vLLM \citep{kwon2023vllm} with the same seed for every request, so attempt
$j$ of every problem shares a random stream. Our estimates and bootstrap intervals assume problems are independent given their solve rates;
the intervals measure uncertainty over problems given these generation streams, not variation across seeds or
software, and we read them as nominal (Appendix~\ref{app:streams} tests the shared streams). The answer is the content of the last \verb|\boxed{}| of a finished attempt, after removing \verb|\text{}|-style wrappers, leading and trailing dollar signs and spaces, and every comma (interior spaces are kept); it counts only if it is then an integer (an optional minus sign and digits). Appendix~\ref{app:streams} gives the parser's edge cases. The generation scripts of the stored runs did not
record revisions or the vLLM version, so their revisions are inferred retrospectively, not recorded
(Appendix~\ref{app:streams}); the additional runs in Sections~\ref{sec:sim}, \ref{sec:design}, \ref{sec:budget}
and~\ref{sec:robust} use the same prompt and record them. The new-seed, 128-attempt and long token-budget runs use random
streams disjoint from the stored runs', assuming the stored runs used the same seeding (Appendix~\ref{app:streams}); the temperature, thinking, model-card, token-budget-check and Olmo-3.1-32B runs reuse
the stored runs' seed, so their agreement with the stored runs is partly shared randomness rather than fully
independent evidence.
Our settings differ from the model cards' recommendations (Table~\ref{tab:settings}), most
importantly in the token budget, which matters for math reasoning evaluations
\citep{hochlehnert2025sober}. Section~\ref{sec:budget} studies the token budget, and
Section~\ref{sec:robust} repeats the main measurement for Qwen3-1.7B with its model card's decoding parameters
at a 32,768-token cap (the card suggests 38,912 for competition math).

\begin{table}[t]
\centering
\small
\begin{tabular}{lll}
\toprule
Model & model card & used here \\
\midrule
Qwen3-1.7B (thinking) & $T$ 0.6, top-$p$ 0.95, top-$k$ 20; 32,768 tokens$^*$ & $T$ 0.6; 8,192 \\
R1-Distill-Qwen-7B & $T$ 0.6, top-$p$ 0.95; 32,768 tokens & $T$ 0.6; 8,192 \\
Qwen3-4B-Instruct-2507 & $T$ 0.7, top-$p$ 0.8, top-$k$ 20; 16,384 tokens & $T$ 0.6; 4,096 \\
Olmo-3-7B-Instruct & $T$ 0.6, top-$p$ 0.95; 32,768 tokens & $T$ 0.6; 4,096 \\
\bottomrule
\end{tabular}
\caption{Sampling settings recommended on each model card and used here (no top-$p$ or top-$k$).
$^*$38,912 for competition math.}
\label{tab:settings}
\end{table}

Overall accuracy is 0.63, 0.75, 0.58 and 0.89. At these token budgets most failures are truncations:
36\%, 21\%, 37\% and 7\% of attempts hit the token budget, which is 96\%, 83\%, 88\% and 61\% of
failures; finished attempts with a wrong integer are 1.2\%, 3.2\%, 4.1\% and 3.3\% of attempts,
and finished attempts without a parsable integer 0.2--1.2\%. At these token budgets, the problems a filter keeps are mostly ones on which the model ran out of
tokens; Olmo-3-7B-Inst truncates least (7\% of attempts), but truncations are still 61\% of its
failures. Re-parsing boxed answers leniently changes little, though one of Olmo-3-7B-Inst's never-solved problems is a
percent-format artifact (Appendix~\ref{app:streams}).
Appendix~\ref{app:checks} reports a screen for answer-key errors and duplicates. Note that
``MATH-500'' means levels 3--5 for the first two models and for Olmo-3.1-32B-Instruct, which uses
the same 281-problem pool, and all levels for the other two.
According to their repository cards, Qwen3-1.7B, Qwen3-4B-Instruct-2507, Olmo-3-7B-Instruct and
Olmo-3.1-32B-Instruct are released under the Apache-2.0 licence and DeepSeek-R1-Distill-Qwen-7B under the MIT licence (it is derived from Qwen2.5-Math-7B,
Apache-2.0). MATH-500 is the 500-problem subset
of the MATH test set (MIT licence) used by \citet{lightman2023verify}; \texttt{math-ai/aime25} and
DAPO-Math-17k carry Apache-2.0 labels and \texttt{MathArena/aime\_2026} a CC BY-NC-SA 4.0 label in their repository
metadata; AIME problems are \copyright{} the Mathematical
Association of America. All models were run offline, for inference only, and the problems were used only for evaluation, with no training
and no redistribution; we report aggregate statistics and, to document answer-key checks, a few answer values, and
distribute no problem text, adaptations or model outputs.

\section{Results}

\subsection{Residual accuracy at matched settings}
\label{sec:matched}

\begin{table}[t]
\centering
\small
\begin{tabular}{lrrcrr}
\toprule
Model & $n$ & kept & formula-free [95\% CI] & BB $-$ FF [95\% CI] & ZIBB $-$ FF [95\% CI] \\
\midrule
Qwen3-1.7B & 1 & 104.2 & 0.161 [0.130, 0.197] & $-$0.007 [$-$0.018, 0.004] & 0.001 [$-$0.008, 0.011] \\              & 2 & 87.5 & 0.088 [0.067, 0.112] & 0.000 [$-$0.010, 0.011] & $-$0.003 [$-$0.013, 0.006] \\              & 4 & 75.0 & 0.044 [0.031, 0.059] & 0.004 [$-$0.006, 0.013] & $-$0.004 [$-$0.010, 0.001] \\              & 8 & 66.0 & 0.018 [0.011, 0.027] & 0.007 [$+$0.000, 0.014] & $-$0.001 [$-$0.003, 0.001] \\
R1-Distill-7B & 1 & 71.6 & 0.236 [0.191, 0.290] & $-$0.006 [$-$0.021, 0.009] & 0.006 [$-$0.007, 0.019] \\              & 2 & 54.7 & 0.116 [0.087, 0.152] & 0.021 [0.005, 0.040] & 0.014 [$-$0.002, 0.029] \\              & 4 & 44.9 & 0.052 [0.035, 0.074] & 0.024 [0.010, 0.040] & 0.007 [$-$0.002, 0.015] \\              & 8 & 38.3 & 0.025 [0.014, 0.040] & 0.015 [0.003, 0.027] & $-$0.002 [$-$0.005, 0.002] \\
Qwen3-4B-Inst & 1 & 1015.8 & 0.150 [0.139, 0.161] & $-$0.002 [$-$0.005, 0.001] & 0.001 [$-$0.002, 0.003] \\              & 2 & 863.6 & 0.081 [0.073, 0.088] & 0.005 [0.001, 0.008] & 0.002 [$-$0.001, 0.005] \\              & 4 & 751.3 & 0.040 [0.035, 0.045] & 0.006 [0.002, 0.009] & 0.001 [$-$0.000, 0.002] \\
Olmo-3-7B-Inst & 1 & 33.2 & 0.337 [0.261, 0.435] & 0.014 [$-$0.004, 0.033] & 0.017 [$-$0.001, 0.035] \\              & 2 & 22.0 & 0.169 [0.116, 0.241] & 0.051 [0.013, 0.097] & 0.039 [0.008, 0.067] \\              & 4 & 16.2 & 0.101 [0.055, 0.168] & 0.025 [$-$0.027, 0.078] & 0.003 [$-$0.027, 0.015] \\
\bottomrule
\end{tabular}
\caption{Residual accuracy $\res(n)$ after $n$ failed attempts, at each model's own token budget.
``Kept'' is the expected number of kept problems under random choice of the $n$ filter attempts.
FF is the formula-free estimate with a 95\% bootstrap interval over problems (200,000 resamples);
the last two columns are the Beta-binomial and ZIBB estimates minus FF, with paired bootstrap
intervals (10,000 resamples, refitted on each); $+$0.000 and $-$0.000 are bounds that round to zero from above and below.
All intervals are pointwise and the comparisons exploratory; allowing for the shared attempt
streams widens Qwen3-4B-Inst's interval at $n=4$ to about [0.032, 0.049] (Appendix~\ref{app:streams}), and its rule
intervals in Table~\ref{tab:design} carry the same caveat. For Olmo-3-7B-Inst the fitted zero inflation is small
($\pi_0 = 0.02$).}
\label{tab:matched}
\end{table}

Table~\ref{tab:matched} gives the residual accuracy at each model's own token budget. A filter that
keeps problems after one failed attempt leaves the reference model at 15--24\% accuracy on
fresh attempts for the three models on mixed pools (34\% for Olmo-3-7B-Inst on its MATH-500 prefix), not 0\%; four failed attempts
leave 4--5\% (10\%). A large share of each kept set
consists of problems with no success in the model's $K$ attempts (46--65\% after one failure and
most, 74--88\%, after four on the mixed pools; 33\% and 68\% for Olmo-3-7B-Inst; some of these are
solvable, Section~\ref{sec:design}); these problems contribute nothing to the formula-free
estimate's numerator but count in its denominator, so its level depends on how many such problems a
pool contains at the given token budget. Part of the spread across models is the
pool (Section~\ref{sec:pool}): Olmo-3-7B-Inst is evaluated only on MATH-500, which it
mostly solves, and on the same 300 problems Qwen3-4B-Inst's residual accuracy at $n=1$ is 0.253.
The Beta-binomial lies above the formula-free estimate at larger $n$ (paired intervals excluding
zero for R1-Distill-7B and Qwen3-4B-Inst at $n \ge 2$, Qwen3-1.7B at $n=8$ and Olmo-3-7B-Inst at
$n=2$), consistent with misspecification near zero: it has no atom at $p=0$. For the three
mixed-pool models the ZIBB's paired intervals include zero (Qwen3-4B-Inst at $n=4$ only just:
a difference of 0.0009 with a lower endpoint at zero), and the
ZIBB fits the success counts better than the Beta-binomial (likelihood-ratio test with the boundary
correction, a 50:50 mixture of $\chi^2_0$ and $\chi^2_1$ \citep{self1987asymptotic}, $p = 0.011$, $0.003$, $0.003$; Appendix~\ref{app:checks}). A better fit does not show
that any problem has $p$ exactly zero. For Olmo-3-7B-Inst the zero inflation
is not significant ($p = 0.19$), and both fits lie above the formula-free estimate at $n=2$.

\subsection{Do the estimators recover a known residual accuracy?}
\label{sec:sim}

Because the formula-free estimate equals all-splits replay, agreement with replay is not
evidence of accuracy. We test the estimators where the truth is known, by simulating benchmarks
with the same number of problems and attempts as the real data. With $p$ drawn from the ZIBB
fitted to each of the three mixed-pool models, over 300 simulated benchmarks per model, the
ZIBB fit shows no detectable bias at $n \in \{1,2,4\}$ (mean errors within $\pm$0.001, with Monte Carlo standard
errors up to 0.0015), while the plain Beta-binomial is biased upward at $n=4$ by 0.005--0.017. For
the formula-free estimate, a run with 2,000 benchmarks per shape, including Olmo-3-7B-Inst's 300
problems with 8 attempts, resolves a small upward bias, as can occur for a ratio estimator: at most 0.001 for Qwen3-1.7B and Qwen3-4B-Inst and
0.003--0.005 at Olmo-3-7B-Inst's shape, where few problems are kept (Monte Carlo standard errors at most 0.001); for
R1-Distill-7B, where that run gave up to 0.003, a run with 200,000 benchmarks gives 0.0012 at $n=1$ and 0.0008 at $n=4$. When $G$ is not in the
ZIBB family (a logit-normal bulk, mean 0.3 and standard deviation 2.0 on the logit scale, with 15\% of problems never
solvable and 10\% always solved),
the formula-free estimate and the ZIBB have mean errors of at most 0.002 at $n \le 4$ at both data
shapes (300 benchmarks), and the Beta-binomial up to 0.011. In the larger run, the 95\% percentile-bootstrap
interval for the formula-free estimate (1,000 resamples) covers the truth in 94.0--95.5\% of
simulated benchmarks at every shape and $n \in \{1,2,4\}$, including 94.5--94.7\% under the misspecified
$G$ (Monte Carlo standard error 0.5 percentage points). The truth here is the population value $\res$ under $G$, so these
are intervals for a population of problems like the pool, not for the fixed pool itself. Appendix~\ref{app:checks} adds a source-stratified bootstrap and a split-half check of the fits.

\paragraph{Fresh attempts.} A further check uses attempts the estimates have not seen. We drew 16
new attempts per problem for Qwen3-1.7B and R1-Distill-7B with a different seed (100000 instead of
0), filtered on the stored attempts, and scored the kept set on the new ones, exactly over all
choices of the filter attempts. The formula-free estimate is within 0.006 of the measured residual
accuracy at every $n \le 15$ (largest differences 0.0045 and 0.0055), with 95\% paired-bootstrap
intervals (1,000 resamples) that include zero and have half-widths of about 0.02 at $n=1$
(Qwen3-1.7B: 0.161 estimated vs 0.159 measured at $n=1$, 0.044 vs 0.046 at $n=4$; R1-Distill-7B:
0.236 vs 0.241 and 0.052 vs 0.057). The estimate is below the measured value at 14 of 15 $n$
(Qwen3-1.7B) and all 15 (R1-Distill-7B); the differences are strongly correlated across $n$, so these
counts are not independent evidence. In relative terms the gap grows as the residual accuracy
shrinks: at $n \ge 8$ the point estimate is 15--53\% (Qwen3-1.7B) and 17--27\% (R1-Distill-7B) below
the measured value, although the intervals for the differences still include zero (they are as wide as
the residual accuracy itself there, so the check has little power at these $n$), and the 2\% rule
read from the new attempts is 9 and 14 attempts instead of 8 and 11. The new R1-Distill-7B run is slightly more accurate overall (0.752 vs 0.745), but the
new Qwen3-1.7B run is not (0.627 vs 0.629), so changes in overall accuracy alone do not explain the common sign (drift can differ between easy and hard problems); the sign may also be chance, since the
differences are strongly correlated across $n$. With 16 new attempts per problem this cannot settle small targets; the
128-attempt hybrid estimate in Section~\ref{sec:design} gives 8 and 11, with intervals that include 9
and 14. Because the formula-free estimate equals all-splits replay, this check tests whether the
stored and the new attempts behave alike rather than the estimator's bias; it also spans a possible
change of software version, since the stored runs did not record theirs. A later new-seed run of Qwen3-4B-Inst at its 4k token budget on the 2,400-problem
pool (eight attempts per problem, seed 400000) gives the same check at every $n \le 7$: the estimate is
within 0.004 of the measured value (0.150 vs 0.151 at $n=1$, 0.040 vs 0.039 at $n=4$), every interval
includes zero (half-width about 0.007 at $n=1$), and the estimate is above the measured value at five
of the seven $n$, so the shortfall seen for the other two models is not general.

\subsection{How many failed attempts? A design rule for moderate targets}
\label{sec:design}

\begin{figure}[t]
\centering
\includegraphics[width=0.55\linewidth]{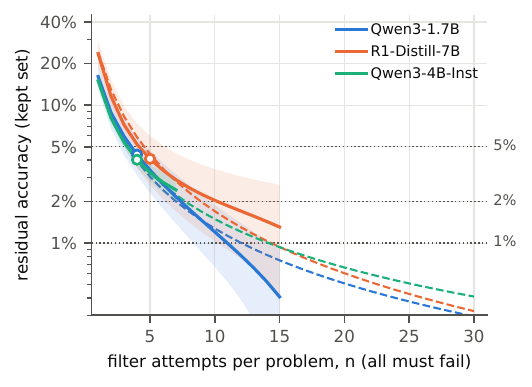}
\caption{Residual accuracy vs.\ number of filter attempts $n$, log scale. Solid: formula-free
estimate (defined for $n \le K-1$) with pointwise 95\% bootstrap intervals (10,000 resamples). Dashed: ZIBB fit; beyond $n = K-1$ it is an
extrapolation that the data do not determine (Section~\ref{sec:design}). Open circles mark each model's formula-free 5\% rule (4, 5 and 4 attempts). Dotted lines mark 5\%,
2\% and 1\%. Olmo-3-7B-Inst (MATH-500 only) is in Table~\ref{tab:matched}.}
\label{fig:leak}
\end{figure}

\begin{table}[t]
\centering
\small
\begin{tabular}{llcccc}
\toprule
Target & Estimate & Qwen3-1.7B & R1-Distill-7B & Qwen3-4B-Inst & Olmo-3-7B-Inst \\
\midrule
5\% & ZIBB         & 4 [3, 5]  & 5 [4, 7]       & 4 [3, 4]  & 8 [5, 15] \\
    & formula-free & 4 [3, 5]  & 5 [4, 7]       & 4 [3, 4]  & $>$7 [5, $>$7] \\
    & other fits   & 4         & 5--6           & 4         & 7--39 \\
    & Beta-binomial & 4        & 7              & 4         & 12 \\
\midrule
2\% & ZIBB         & 8 [6, 10] & 9 [7, 14]      & 8 [7, 10] & 15 [7, 37] \\
    & formula-free & 8 [6, 10] & 11 [7, $>$15]  & $>$7 [7, $>$7] & $>$7 \\
    & other fits   & 8--9      & 9--208         & 8--10     & 15--228 \\
    & Beta-binomial & 10       & 17             & 10        & 29 \\
\bottomrule
\end{tabular}
\caption{Failed attempts needed for a residual accuracy at or below the target, with 95\% bootstrap
intervals (10,000 resamples; the ZIBB is refitted on each). The formula-free estimate is defined only up to $n = K-1$. ``Other
fits'': a sensitivity range, not identified bounds, over the nonparametric maximum-likelihood
estimate (NPMLE; on a 402-point grid, solved to a certified optimum, with the same rules on a
20,000-point grid) and over models with an
atom at a small $p = d \in \{0.0025, 0.005, 0.01, 0.02, 0.03, 0.05\}$ in place of the ZIBB's atom
at zero whose log-likelihood is at most 2 below the ZIBB's. ``Beta-binomial'': the plain fit's point estimate, which the
likelihood-ratio test rejects against the ZIBB for the three mixed pools. Olmo-3-7B-Inst is evaluated on MATH-500
only. We omit a 1\% target: the formula-free estimate reaches it within the data only for
Qwen3-1.7B (11 [9, 15]), and elsewhere it depends on extrapolation that these data do not determine
(Section~\ref{sec:design}).}
\label{tab:design}
\end{table}

Inverting the estimated residual accuracy gives the number of failed attempts a filter should
require (Figure~\ref{fig:leak}, Table~\ref{tab:design}). For a 5\% target, the ZIBB, the
formula-free estimate and the other fits agree on four attempts for Qwen3-1.7B and Qwen3-4B-Inst
and five to six for R1-Distill-7B. On the easy MATH-500 pool, Olmo-3-7B-Inst needs more than the
seven attempts its data cover, and fits whose log-likelihood is within 2 of the ZIBB's (or above it) put the
number anywhere from 7 to 39, so we do not consider its rule determined. These rules are point
estimates, not a procedure that guarantees the target, and the 5\%, 2\% and 1\% targets are
illustrative tolerances that a builder should choose for the intended use. A stricter rule, the
smallest $n$ whose upper end of the 95\% bootstrap interval (the 97.5th percentile; 200,000
draws, as in Table~\ref{tab:robust}) is at most 5\%, needs 5, 7 and 4 attempts for
the three mixed-pool models (for R1-Distill-7B the bound at six attempts is 0.0502--0.0504 in two sets of draws, so 6 versus 7
is borderline; with the 95th percentile instead it needs 5, 6 and 4); for 2\% it needs
10 for Qwen3-1.7B and more attempts than the data cover for the other two. These intervals are
pointwise, and the rule picks $n$ after inspecting the whole curve, so it is a heuristic rather than
a simultaneous confidence procedure. We therefore simulated the whole procedure (Appendix~\ref{app:procsim}; 10,000 pilots per case, drawn from the
fitted ZIBBs or the misspecified $G$ above, 1,000 resamples each; Monte Carlo standard errors at most 0.5 percentage
points). For a 5\% target, the point-estimate rule chose too few attempts in
12--27\% of the 281-problem pilots and 3\% of the 2,400-problem pilots, and the upper-end rule in at most 0.7\%, for
these distributions. Because a single kept set's accuracy varies around $\res(n)$, a new benchmark built from a fresh
pool of the same size with the chosen $n$ had an expected accuracy above 5\% in 28--34\% of the 281-problem cases under the point rule
and 7--8\% under the upper-end rule, and its observed score with one fresh evaluation attempt per kept problem
exceeded 5\% in 36--40\% and 20--23\% of cases. For a 2\% target the upper-end rule often found no rule within the
pilot's attempts (with eight attempts per problem, none in 99.8\% of pilots, and every rule it found was too small), and the long token-budget upper-end rules of Section~\ref{sec:robust} were not simulated.

For the marginal computational cost of filtering, excluding the pilot: with early stopping, the point-estimate 5\% rules (4, 5 and 4
attempts) use 1.97, 1.78 and 2.11 attempts per candidate, but the extra attempts fall on long, mostly truncated
failures, so they generate 2.42, 2.42 and 2.63 times the tokens of a one-attempt filter per candidate and, because
they also keep fewer problems (27\%, 15\% and 31\% of the pool against 37\%, 25\% and 42\%), 3.4, 4.1 and 3.6 times
per kept problem (Appendix~\ref{app:procsim} gives the stricter and long token-budget rules).

Smaller targets are a different matter. Beyond the observed attempts, the answer depends on
whether the hardest problems have $p$ exactly zero or merely small, which 8--16 attempts per
problem cannot distinguish. Replacing the ZIBB's atom at $p=0$ by an atom at $p=d$ changes the fit
little but the answer a lot. With $d = 0.01$, the log-likelihood is 0.9 and 1.8 higher than the
ZIBB's for R1-Distill-7B and Qwen3-4B-Inst; for Qwen3-1.7B the fitted atom has weight zero, so this
fit is the plain Beta-binomial, 2.6 lower; the 2\% rule becomes 10
attempts for all three mixed-pool models, and the 1\% rule becomes 21 (Qwen3-1.7B), 96
(R1-Distill-7B) and 53 (Qwen3-4B-Inst) instead of 13--15. For R1-Distill-7B an atom at $d = 0.02$
also fits slightly better than the ZIBB and puts the 2\% rule at 56 attempts, because the residual
accuracy then levels off just above 2\%; the formula-free estimate itself reaches 2\% only at 11
attempts, with an interval extending past the data. The NPMLE puts the 1\% rule at 11, 21 and 18
attempts (Appendix~\ref{app:procsim} describes the solver).

Simulations at each model's data shape confirm the failure mode (Appendix~\ref{app:procsim}): when the ZIBB is
correct, its median estimate is within one attempt of the truth for every target (single benchmarks vary), but when
the never-solved problems instead have small positive solve rates, the 1\% rule is underestimated by three to five
attempts ($p \sim U(0, 0.01)$) and, with $p \sim U(0, 0.03)$, the 2\% rule by three to four attempts and the 1\% rule
badly, with the 95th percentile below the truth.

We collected many fresh attempts on the rarely solved problems. For the problems each model rarely
solves (Qwen3-1.7B: the 86 with at most 4 of 16 successes; R1-Distill-7B: the 51 with at most 4 of
16; Qwen3-4B-Inst: a random 100, drawn without replacement with NumPy's \texttt{default\_rng(0)}, of the 794 with at most
1 of 8), we drew 128 new attempts per problem with a new seed. The whole-pool estimate is a hybrid:
these problems contribute the formula-free estimates from their 128 attempts (Qwen3-4B-Inst's
sample weighted to the size of its stratum, 794/100), and the other problems the posterior means of
$p(1-p)^n$ and $(1-p)^n$ given their stored attempts, under the Beta part of the ZIBB fitted to the
stored run. The bootstrap resamples the stored problems with replacement (so the measured
problems, including Qwen3-4B-Inst's sample of 100, are resampled too), reweights the measured sample
to its stratum's size in the resample and refits the prior; these intervals are nominal, since we
did not check their coverage by simulation. Of the problems never solved in the stored
attempts, 12 of 61 (Qwen3-1.7B), 10 of 33 (R1-Distill-7B) and 24 of the 84 in the sample (Qwen3-4B-Inst) were
solved at least once in 128 attempts; the mean solve rate over all of these never-solved problems is
0.006, 0.013 and 0.014, and over those solved at least once 0.029, 0.043 and 0.048. The hybrid
rule for 5\%/2\%/1\% is 4 [3, 5] / 8 [6, 10] / 12 [10, 16] attempts (Qwen3-1.7B), 5 [4, 7] / 11 [8,
16] / 19 [13, 28] (R1-Distill-7B) and 4 [3, 4] / 8 [6, 10] / 14 [11, 18] (Qwen3-4B-Inst), with 95\%
bootstrap intervals (20,000 resamples), against ZIBB extrapolations of 4/8/13,
5/9/15 and 4/8/15. Some extrapolations fall outside these nominal intervals: the hybrid 1\% intervals exclude the
plain Beta-binomial's 1\% rules (21, 34 and 20) and those of the atom at $p = 0.01$ (21, 96 and 53), and include the
ZIBB's and the NPMLE's (11, 21 and 18, the last at the upper end of Qwen3-4B-Inst's interval); the ZIBB's point estimates
agree with the hybrid ones within one attempt for two models, and for R1-Distill-7B agree at 5\% and differ by two and four
attempts at 2\% and 1\%. The hybrid is partly model-based, and the intervals
share the stored data and omit the uncertainty of the competing fits, so this is not a paired test of the alternatives. The
hybrid 2\% rules fall inside the ranges of Table~\ref{tab:design} and far from the most
pessimistic fits (R1-Distill-7B: 11, against 56--208). Replacing the prior by Beta(1,1) or Beta(0.5,0.5) changes no rule, and a posterior from the NPMLE moves the rules by at most one attempt
(Appendix~\ref{app:procsim}). Here the ZIBB's extrapolation was close, but the data do not determine it and the simulations above show how it can
fail, so builders who need a small residual accuracy should measure it: many attempts on the problems with no or few
successes in a pilot, weighted to their share of the pool and combined with the other problems as above. Our extrapolation tests concern the ZIBB and the alternatives of
Table~\ref{tab:design}; we did not test richer Beta mixtures \citep{tironi2026fewtrials}.

\subsection{The candidate pool matters}
\label{sec:pool}

\begin{figure}[t]
\centering
\includegraphics[width=0.55\linewidth]{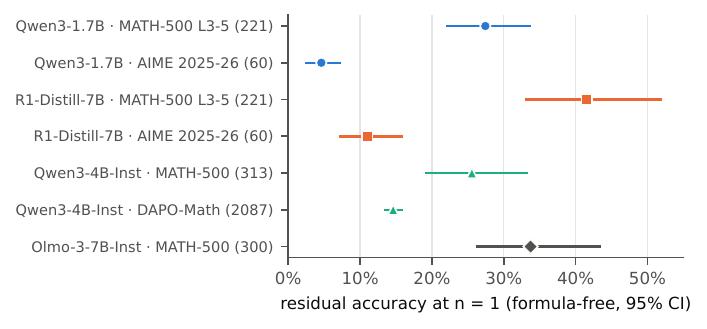}
\caption{Residual accuracy at $n=1$ by problem source (formula-free, 95\% bootstrap intervals, 10,000 resamples),
with AIME 2025 and 2026 pooled. Numbers in parentheses are problem counts.}
\label{fig:pool}
\end{figure}

The residual accuracy depends on how much of the pool sits at intermediate solve rates
(Figure~\ref{fig:pool}). On MATH-500, which these models mostly solve, the residual accuracy at
$n=1$ is 0.26--0.42 and at $n=4$ 0.09--0.11 (levels 3--5 for Qwen3-1.7B and R1-Distill-7B, all
levels for Qwen3-4B-Inst and Olmo-3-7B-Inst): the few failures are mostly unlucky attempts on
solvable problems. On AIME problems it is 0.046 [0.025, 0.073] for Qwen3-1.7B and 0.110
[0.072, 0.156] for R1-Distill-7B at $n=1$, and 0.018 and 0.034 at $n=4$; on DAPO-Math it is 0.146
at $n=1$ and 0.038 at $n=4$. Within a model, the formula-free 5\% rule is one attempt on AIME
problems and seven on MATH-500 for Qwen3-1.7B, three and eight for R1-Distill-7B, and four on
DAPO-Math against more than seven on MATH-500 for Qwen3-4B-Inst. These are point estimates on
small pools (the AIME interval for Qwen3-1.7B at $n=1$, [0.025, 0.073], straddles 5\%), but the
contrast between pools is large. In the 281-problem pool, MATH-500 problems are 50\% (Qwen3-1.7B) and 41\% (R1-Distill-7B) of the
problems kept at $n=1$ but contribute 86\% and 73\% of the residual-accuracy numerator, so the headline numbers in Table~\ref{tab:matched} are specific to these pools,
and a design rule estimated on one pool should not be transferred to another.

\subsection{Token-budget drift}
\label{sec:budget}

\begin{figure}[t]
\centering
\includegraphics[width=\linewidth]{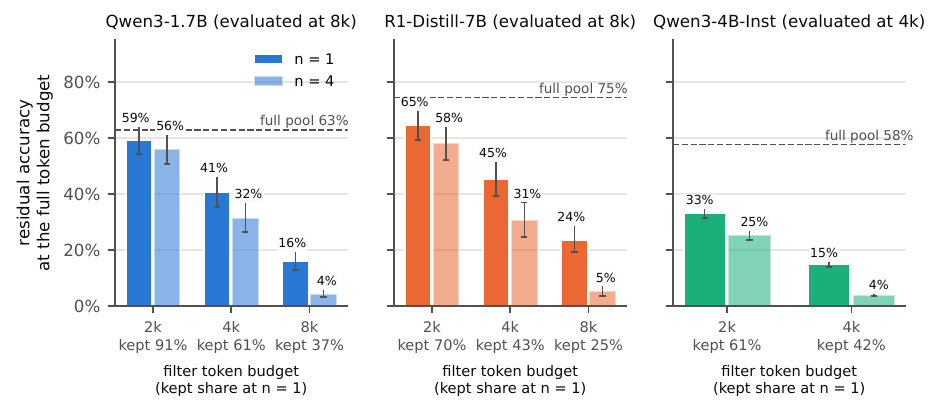}
\caption{Filtering at a smaller token budget than the evaluation token budget. Problems are filtered
at the token budget on the x-axis ($n$ attempts all fail, truncation counts as failure) and evaluated
at the model's cap. Below each group: share of problems kept at $n=1$. Dashed: full-pool
accuracy at the cap. Error bars: 95\% bootstrap intervals over problems (10,000 resamples).
Smaller token budgets are simulated by cutting each attempt at that token budget.}
\label{fig:budget}
\end{figure}

A filter run with a small token budget treats truncated attempts as failures; evaluated with a
larger token budget, many kept problems are solved. Figure~\ref{fig:budget} shows the effect with its
baselines (the kept set is scored on the attempts outside the filter attempts, exact over all filter splits). With a 4k-token filter and 8k-token evaluation, the residual accuracy at $n=1$ is 0.406
(Qwen3-1.7B, 61\% of problems kept) and 0.454 (R1-Distill-7B, 43\% kept), against 0.161 and 0.236
when filter and evaluation token budgets match; requiring four failed attempts still leaves 0.315 and
0.307. At a 2k-token filter the filter keeps 91\% and 70\% of problems, so the residual accuracy
(0.593 and 0.648) approaches the full-pool accuracy (0.629 and 0.745): the filter does little.
Even at matched token budgets the residual accuracy grows with the token budget (Qwen3-1.7B at $n=1$: 0.037
at 2k, 0.085 at 4k, 0.161 at 8k; formula-free 5\% rules of 1, 2 and 4 attempts), consistent with a larger
token budget turning more problems into partially solvable ones (we did not test this mechanism directly). Smaller token budgets are simulated by cutting each attempt at that token budget; since the model is not told
its token budget, this should have the same distribution as running with the smaller token budget, and we
observe close agreement. Real 4k runs match the stored 8k runs cut at 4k, and a 16k run cut at 8k matches the stored 8k run
(Appendix~\ref{app:checks}); those runs
share the stored runs' seed, so the agreement is partly shared randomness, but filtering on a real 4k run and
evaluating on the new-seed 8k run gives 0.404 and 0.464 at $n=1$, against the simulated 0.406 and 0.454 (intervals for the differences include zero;
Appendix~\ref{app:checks}). For Qwen3-4B-Inst, a 2k-token filter
evaluated at 4k gives 0.331 at $n=1$ and 0.252 at $n=4$, against 0.150 and 0.040 at matched
token budgets. In these settings, halving the filter token budget roughly doubles the residual accuracy at $n=1$ and
multiplies it about six- to sevenfold at $n=4$ (more at a quarter of the token budget), so four failed
attempts still leave a substantial residual accuracy. Beyond 8k it rises to 0.223 at $n=1$ in the 16k run (paired difference
from the stored 8k run 0.062 [0.021, 0.105]) and is similar, 0.226, with the model card's decoding parameters at a
32,768-token cap (Section~\ref{sec:robust}); at $n=4$ neither differs significantly from the stored run
(0.049 and 0.056 vs 0.044). A Qwen3-1.7B filter run at 8k and evaluated at 16k leaves 0.433 at $n=1$ and
0.276 at $n=4$ (filtering on the 16k run's attempts cut at 8k, exact over all filter splits).

\subsection{Kept problems are often solvable}
\label{sec:solvable}

The residual accuracy is an average; a model-free view asks how many kept problems are ever
solved (the complement of the never-solved shares in Section~\ref{sec:matched}). Averaged over random choices of the filter attempts, 41\% (Qwen3-1.7B, 15 remaining
attempts), 54\% (R1-Distill-7B, 15) and 35\% (Qwen3-4B-Inst, 7) of problems kept after one failure
are solved at least once on the remaining attempts; after four failures, 19\%, 26\% and 12\%.
For Olmo-3-7B-Inst on MATH-500 the shares are 67\% and 32\%.
These are lower bounds on the share of kept problems that are solvable within the token budget. We
therefore describe kept problems as \emph{unsolved within the token budget} rather than unsolvable.

\subsection{Other models and multiple filters}
\label{sec:cross}

Benchmarks filtered with one model are used to evaluate others. With random choice of filter
attempts, when Qwen3-1.7B filters at $n=1$, R1-Distill-7B scores 0.406 on the kept set (0.745 on
the full set); when R1-Distill-7B filters, Qwen3-1.7B scores 0.135 (0.629). After four failed attempts by
Qwen3-1.7B, R1-Distill-7B still scores 0.254. Requiring both models to fail one attempt each keeps
62 problems on average, on which the held-out accuracies of R1-Distill-7B and Qwen3-1.7B, each scored on its own attempts
outside its filter attempt, are 0.175
and 0.047, and 48\% are solved at least once by one of them on the remaining attempts; with four
attempts each, 42.5 problems, 0.043 and 0.004, and 25\%. Multiple filter models lower the
residual accuracy for each other but do not remove it.

Appendix~\ref{app:checks} gives the residual accuracy under threshold rules and under a single-model analogue of
SimpleQA's rule.

\subsection{Robustness}
\label{sec:robust}

\begin{table}[!tp]
\centering
\small
\resizebox{\linewidth}{!}{%
\begin{tabular}{llcccccc}
\toprule
Model & Setting & accuracy & truncated / failures & $\res(1)$ & $\res(4)$ & 5\% rule & upper end \\
\midrule
Qwen3-1.7B & stored: $T$ 0.6, 8k & 0.629 & 96\% & 0.161 & 0.044 & 4 [3, 5] & 5 \\
 & new seed & 0.627 & 97\% & 0.159 & 0.043 & 4 [3, 5] & 5 \\
 & thinking off, 4k & 0.551 & 8\% & 0.186 & 0.055 & 5 [4, 7] & 7$^*$ \\
 & $T$ 1.0, 8k & 0.636 & 97\% & 0.153 & 0.043 & 4 [3, 5] & 5 \\
 & $T$ 0.6, 16k & 0.770 & 72\% & 0.223 & 0.049 & 4 [3, 7] & 7 \\
 & $T$ 0.6, 32k, seed A & 0.810 & 8\% & 0.231 & 0.061 & 6 [4, 11] & 11 \\
 & $T$ 0.6, 32k, seed B & 0.803 & 6\% & 0.231 & 0.068 & 7 [4, $>$15] & $>$15 \\
 & $T$ 0.6, 32k, pooled & 0.807 & 7\% & 0.231 & 0.064 & 6 [4, 10] & 10$^*$ \\
 & model card, 32k & 0.810 & 10\% & 0.226 & 0.056 & 5 [4, 8] & 8$^*$ \\
R1-Distill-7B & stored: $T$ 0.6, 8k & 0.745 & 83\% & 0.236 & 0.052 & 5 [4, 7] & 7$^*$ \\
 & new seed & 0.752 & 83\% & 0.228 & 0.060 & 5 [4, 8] & 8$^*$ \\
 & $T$ 0.6, 32k, seed A & 0.818 & 9\% & 0.271 & 0.076 & 6 [4, 9] & 9$^*$ \\
 & $T$ 0.6, 32k, seed B & 0.820 & 8\% & 0.248 & 0.066 & 6 [4, 9] & 9$^*$ \\
 & $T$ 0.6, 32k, pooled & 0.819 & 9\% & 0.260 & 0.069 & 6 [4, 8] & 8 \\
Olmo-3.1-32B-Inst & $T$ 0.6, 4k & 0.715 & 79\% & 0.173 & 0.039 & 4 [3, 5] & 5 \\
\midrule
Qwen3-4B-Inst$^\dagger$ & stored: $T$ 0.6, 4k & 0.577 & 88\% & 0.150 & 0.040 & 4 [3, 4] & 4 \\
 & new seed, 4k & 0.579 & 88\% & 0.147 & 0.037 & 4 [3, 4] & 4 \\
 & $T$ 0.6, 16k, seed A & 0.783 & 14\% & 0.282 & 0.081 & 7 [6, $>$7] & $>$7 \\
 & $T$ 0.6, 16k, seed B & 0.779 & 14\% & 0.280 & 0.081 & 7 [6, $>$7] & $>$7 \\
 & $T$ 0.6, 16k, pooled & 0.781 & 14\% & 0.281 & 0.082 & 7 [6, 8] & 8 \\
\bottomrule
\end{tabular}%
}
\caption{Residual accuracy under other settings (formula-free estimates; 281-problem pool with 16 attempts per
problem, 32 in the pooled rows, except Qwen3-4B-Inst$^\dagger$: 2,400-problem pool with 8 attempts, 16 pooled). ``Truncated / failures'' is the share of failed attempts that hit the
token budget. The 5\% rule is the formula-free number of failed attempts, with a 95\% problem-bootstrap interval for it, and
``upper end'' the number at which the 97.5th percentile of the bootstrapped residual accuracy reaches 5\% (200,000
common problem-bootstrap draws per row; nominal, not calibrated; $^*$: that percentile is within 0.0003 of 5\% at the
crossing or one attempt before it, so the entry, and the nearby end of the rule's interval, could differ by one). ``Model card'': top-$p$ 0.95, top-$k$
20 and 32,768 tokens (the card suggests 38,912 for competition math). The ``new seed'' rows are
that run's own estimates; Section~\ref{sec:sim} instead filters on the stored attempts and scores on
the new ones, which gives 0.241 rather than 0.228 for R1-Distill-7B at $n=1$. The long token-budget rows with
$T$ 0.6 use two new seeds each (A: 300000, B: 500000 for the 281-problem runs, 600000 for Qwen3-4B-Inst), run on
different machines; ``pooled'' combines both. $^\dagger$On the 2,400-problem pool with 8
attempts per problem (16 pooled); ``$>$7'' and ``$>$15'' mean beyond the failed attempts the runs can evaluate.}
\label{tab:robust}
\end{table}

We repeated the measurement on the 281-problem pool under other settings, with 16 new attempts per
problem (Table~\ref{tab:robust}). Turning thinking off for Qwen3-1.7B (and halving the token budget to 4k) makes failures wrong answers
rather than truncations (8\% of failures truncate instead of 96\%), yet the residual accuracy is
0.186 at $n=1$ and 0.055 at $n=4$. Temperature 1.0 leaves it essentially unchanged (0.153 and
0.043, against 0.161 and 0.044 at 0.6). With the model card's decoding parameters at a 32,768-token cap, where accuracy rises to 0.810
and truncation is 10\% of failures, it is larger after one failure, 0.226 against 0.161 (paired
difference 0.065 [0.019, 0.120]); after four failures, 0.056 against 0.044 is within noise
([$-$0.012, 0.040]). Olmo-3.1-32B-Instruct, a 32B
model from another family, gives 0.173 and 0.039 at 4,096 tokens.

With the common settings and token budgets large enough that few failures are truncations, more failed
attempts are needed. These long token-budget runs (32,768 tokens for Qwen3-1.7B and R1-Distill-7B, 16,384 for Qwen3-4B-Inst)
were each run twice, with new seeds on different machines (Table~\ref{tab:robust}; Appendix~\ref{app:long} gives their plan,
its timing and the agreement between seeds, which is approximate at moderate $n$ and weaker in the tail). Pooled over both seeds (32 attempts per problem, 16 for Qwen3-4B-Inst), which treats the two
seeds' attempts as exchangeable, Qwen3-1.7B (accuracy 0.807, 7\% of failures truncated) leaves 0.231 after one failure and
0.064 after four, R1-Distill-7B (0.819, 9\%) 0.260 and 0.069, and Qwen3-4B-Inst (0.781, 14\%) 0.281 and 0.082, against
0.161 and 0.044, 0.236 and 0.052, and 0.149 and 0.039 at the main token budgets (Qwen3-4B-Inst's 4k runs pooled the same
way). The paired differences from the main token budget (the stored run for the two thinking models, the pooled 4k runs for
Qwen3-4B-Inst) are clear for Qwen3-4B-Inst (0.133 [0.117, 0.150] at $n=1$, 0.042
[0.033, 0.052] at $n=4$) and for Qwen3-1.7B at $n=1$ (0.070 [0.027, 0.120]), but within noise for Qwen3-1.7B at $n=4$
(0.020 [$-$0.004, 0.046]) and for R1-Distill-7B at both (0.024 [$-$0.022, 0.067] and 0.017 [$-$0.006, 0.043]; 2,000
paired resamples). The point estimate of the 5\% rule rises in all three, from 4, 5 and 4 attempts to 6, 6 and 7
(intervals [4, 10], [4, 8] and [6, 8]), but a paired problem bootstrap of the rise (200,000 resamples, discrete percentiles) excludes zero only for
Qwen3-4B-Inst (a nominal interval for an integer first-crossing statistic, which agrees with the smooth paired
differences of $\res(1)$ and $\res(4)$ above): $+3$ [2, 4], against $+2$ [0, 6] for Qwen3-1.7B and $+1$ [$-1$, 3] for R1-Distill-7B. Pooling the
main token-budget runs of the two thinking models the same way (stored and new seed, 32 attempts per problem) leaves their 5\%
rules at 4 and 5 and the rises at $+2$ [0, 5] and $+1$ [$-1$, 3] (Qwen3-1.7B's upper end is borderline: 2.4\% of
resamples rise by six or more). These intervals resample problems with each
condition's runs fixed, so they omit run-to-run variation, which is not small here: R1-Distill-7B's two long token-budget
seeds differ by 0.023 at $n=1$, about as much as its long-minus-main shift (0.024). The stricter rule,
which requires the upper end of the interval to be at most 5\%, goes from 5, 7 and 4 to 10, 8 and 8 with the pooled 32 (16)
attempts per problem; it depends on the number of attempts per problem, and with a single 16-attempt run it is 9 to more
than 15 (single-run upper ends near the 5\% margin move by one between sets of draws). Every pairing of a main token-budget run with a long token-budget seed raises the point rule (by 2 or 3, 1, and 3 attempts). These rules keep few problems: at the pooled long token-budget point rules the expected kept sets are 30, 26 and 230
problems (11\%, 9\% and 10\% of the pools), against 75, 43 and 751 at the main token-budget rules. In all, at each model's main
token budget, and in the settings of Table~\ref{tab:robust} where most failures are truncations, the
formula-free point estimate of the 5\% rule is four or five attempts, with 95\% bootstrap intervals
for the number of attempts reaching up to eight and upper-end rules of four to eight; in the settings where few failures
are truncations (thinking off, the model card at 32k, and the pooled long token-budget runs; a grouping we made after seeing the
long token-budget results) the point estimate is five to seven, with intervals reaching 10 and upper-end rules of 7--10 (pooled long token-budget runs; a
single long token-budget run's interval can reach beyond 15). The 2\% rule varies more and is unresolved at several token budgets (Appendix~\ref{app:long}). Because the temperature, thinking and model-card runs share the stored runs' seed
(Section~\ref{sec:data}), their agreement is not fully independent evidence. Mismatched
temperatures barely matter either: filtering on the temperature-1.0 run and evaluating on the stored
0.6 run gives 0.148 at $n=1$ and 0.041 at $n=4$, and the reverse 0.165 and 0.045, against 0.161 and
0.044 when both are at 0.6.

In our checks on two models (Qwen3-1.7B here, Olmo-3.1-32B in Appendix~\ref{app:checks}), a greedy filter does not
avoid the effect when evaluation samples: on Qwen3-1.7B it behaves much like a single
failed sampled attempt (0.170 against 0.161), and greedy filtering is not reproducible on this implementation
(Appendix~\ref{app:checks}).

Appendix~\ref{app:checks} reports Olmo-3.1-32B as a filter and as an evaluated model.

\section{Recommendations}
\label{sec:recs}

\begin{table}[!tp]
\centering
\small
\begin{tabular}{p{0.42\linewidth}p{0.52\linewidth}}
\toprule
Report & Why \\
\midrule
Token budget of the filter and of evaluation & in our checks, a smaller filter token budget left far more solvable (Section~\ref{sec:budget}) \\
Temperature, prompt and answer parser & they define the solve rate $p$ (Section~\ref{sec:method}) \\
Seed policy and inference software version & shared streams and numerics affect what is measured (Section~\ref{sec:data}) \\
Number of failed attempts $n$ per filter model & it sets the residual accuracy (Section~\ref{sec:design}) \\
Each filter model's fresh-attempt accuracy on the kept set & not the 0\% implied by construction \\
Share of kept problems solved at least once & a model-free lower bound on the share solvable within the token budget (Section~\ref{sec:solvable}) \\
\bottomrule
\end{tabular}
\caption{Reporting checklist for a benchmark built by filtering on model failure.}
\label{tab:checklist}
\end{table}

For benchmark builders who filter by model failure:
\begin{enumerate}
  \item Require several failed attempts, not one, at least on mixed or easy pools (on our AIME subset one failed
  attempt already gave Qwen3-1.7B a point estimate below 5\%, with an interval up to 7\%), and estimate the number on a
  pilot from your own pool at your evaluation token budget. On our mixed pools four to five failed attempts gave point
  estimates of about 5\% at each model's main token budget, where most failures are truncations, and six to seven at 32k
  tokens (16k for Qwen3-4B-Inst), where few are (a rise clear for one of three models, in a grouping made after the
  results); requiring the upper end of the 95\% interval to be at most 5\% takes four to seven at the main token budgets (eight in one new-seed run) and eight to ten at the long token budgets with 32
  attempts per problem (16 for Qwen3-4B-Inst), more from a 16-attempt pilot (Sections~\ref{sec:design} and~\ref{sec:robust}). Both rules target the expected residual accuracy of the filter
  model on the pool they were estimated on, not a guarantee for one benchmark (in simulation, after a 281-problem pilot, a new benchmark built from an independent pool of the same size with
  the point rule had an expected accuracy above 5\% in 28--34\% of cases, 7--8\% with the stricter rule), and other models can score much higher on
  the kept set (Section~\ref{sec:cross}). With early stopping, the main token-budget point rules (4, 5 and 4 attempts) use about two attempts per candidate on average but 3.4--4.1 times the generated tokens per kept problem of a one-attempt filter (3.6--5.4
  times for the stricter rules); easy pools need more attempts (Section~\ref{sec:pool}).
  \item For smaller targets, measure the residual accuracy with many attempts on the problems with no or few
  successes in a pilot, weighted to their share of the pool and combined with the rest (Section~\ref{sec:design});
  a parametric fit from a few attempts is not determined by the data beyond them (a plain Beta-binomial and, for two models, an atom at $p=0.01$ gave 1\% rules outside the nominal intervals of our 128-attempt
  hybrid estimates, which were at most four attempts from the ZIBB's).
  \item Filter at the token budget that will be used for evaluation, and report the items in
  Table~\ref{tab:checklist} with the benchmark. In our limited checks the token budget produced the largest contrast and a temperature
  mismatch little (0.6 vs 1.0, one model); we used a single prompt, so matching it is a precaution; if later evaluations use larger token budgets than the filter, expect the residual
  accuracy to grow
  (Section~\ref{sec:budget}).
  \item Report the reference model's accuracy on the kept set with fresh attempts, not the 0\%
  implied by construction, and the share of kept problems solved at least once.
  \item Describe kept problems as unsolved within the stated token budget.
  \item Estimate from all attempts rather than one fixed split: use the formula-free estimate, or
  replay many random splits and divide the held-out accuracy summed over kept problems and splits by
  the number kept summed over splits (averaging each split's accuracy instead estimates the
  slightly different expected accuracy of one constructed benchmark; Section~\ref{sec:method}).
  Check estimates on fresh attempts.
\end{enumerate}

\section{Related work}

Adversarial filtering was popularized in NLP benchmarks to remove items that models solve through artifacts
\citep{zellers2018swag,zellers2019hellaswag,sakaguchi2019winogrande,lebras2020aflite}, and
model-in-the-loop collection keeps items that fool a model \citep{nie2020anli,kiela2021dynabench}. \citet{phang2021adversarial} find that filtering evaluation data
against adversary models yields harder sets, but that model rankings can be sensitive to the
choice of adversary, and that on adversarially collected datasets the adversary model is affected
disproportionately;
\citet{bowman2021fix} discuss what such filtering does to what a benchmark measures. Recent
benchmarks filter against frontier models \citep{wei2024simpleqa,phan2025hle}, and HLE notes the
non-zero accuracy that noise in model inference produces on its filtered set; we study the
analogous effect in a controlled setting and give a way to plan for it. MathArena Apex distinguishes selecting problems with a few attempts from evaluating models with
many \citep{matharena2025apex}, the distinction this paper quantifies. Solve-rate filtering also
appears in reinforcement learning: Big-Math keeps reformulated problems that a model solves at least once in a few sampled rollouts, but drops those
one model always solves \citep{albalak2025bigmath}, and DAPO's dynamic sampling
drops prompts whose sampled accuracy is 0 or 1 from training batches \citep{yu2025dapo}. Label
errors are common in benchmarks and can hide among items that models fail
\citep{vendrow2025platinum}. Dataset cartography likewise characterizes items by how variable a model's confidence in the correct label is
during training \citep{swayamdipta2020cartography}, and item difficulties estimated from many models' results are used to compress
benchmarks \citep{polo2024tinybenchmarks}.

On estimation, pass@$k$ was introduced by \citet{kulal2019spoc}, \citet{chen2021codex} introduced its unbiased estimator and
\citet{yao2024taubench} the pass$^k$ estimator; both are special cases of the classical unbiased
estimates of $p^j(1-p)^n$ \citep{lehmann1998tpe}. Repeated sampling raises coverage with the
number of attempts \citep{brown2024monkeys}, and simple statistical models explain the shape of
this curve \citep{levi2024inference}; the residual accuracy is its hazard.
\citet{schaeffer2025monkeys} and \citet{kazdan2025passk} model pass@$k$ with Beta-family
distributions and show that the mass of solve rates near zero governs its growth;
\citet{kazdan2025passk} also allocate more samples to harder problems, as we recommend for pilots;
recovering a distribution of solve rates from a few trials per item has known limits
\citep{tian2017populations,vinayak2019mle}; and
\citet{tironi2026fewtrials} fit Beta mixtures to estimate several metrics from few trials and
report more accurate estimates of repeated-success metrics than naive estimation when extrapolating beyond the
observed trials. Residual accuracy
at small targets is a ratio conditioned on rare survival and depends more on the mass near zero;
there we find that models fitting the data about equally well disagree, so such extrapolation is
worth checking against more attempts. The two findings are compatible.
Regression to the mean under selection is a classical topic \citep{efron2011tweedie}; test theory
shrinks an observed score toward the group mean to estimate a true score \citep{lord1968statistical}. Inference on the selected best of several noisy estimates is also well studied \citep{andrews2024winners}. Choosing a construction rule after inspecting the same data is a form of adaptive data analysis \citep{dwork2015reusable}. On
evaluation noise more broadly, \citet{miller2024errorbars} and \citet{madaan2024variance} treat
the statistics of evaluation data and seed variance, \citet{alvarado2025repetitions} study repeated evaluation runs with
mixed-effects models, and \citet{hochlehnert2025sober} show that
math reasoning scores are sensitive to decoding parameters, seeds and token budgets. We did not find
work that measures the residual accuracy of filter-by-failure construction across models,
pools and token budgets, or gives a design rule for the number of filter attempts.

\section{Limitations}

Our models are open-weight models of up to 32B parameters and our problems are math
problems with integer keys. Most of our measurements use token budgets below the model cards' recommendations, where most
failures are truncations. At long token budgets, where failures are mostly wrong answers, the point estimate of the 5\% rule is six or seven attempts
instead of four or five (three models, two seeds each; Section~\ref{sec:robust}), but the rise is clear only for
Qwen3-4B-Inst and within noise for the other two, so our main token-budget numbers may understate what a long token-budget benchmark
needs; we tested the model card's decoding parameters for one model only, and each model was run with two seeds at only
one token budget where failures are mostly wrong answers (32k, or 16k for Qwen3-4B-Inst). The design rule is
a point-estimate rule for moderate targets, estimated on one pool per model, not a calibrated
procedure; small targets need many attempts per problem, which we ran for three models on their
rarely solved problems. We used a single prompt, and the main stored runs a single seed (the
new-seed check covers three models). The Olmo-3-7B-Inst run covers only MATH-500 problems. We did not test for contamination; AIME 2026, used for Qwen3-1.7B, R1-Distill-7B and
Olmo-3.1-32B-Inst, postdates all three models' revisions (the latest, Olmo-3.1-32B-Inst's, is from
2026-01-05). No analysis plan was registered; the long token-budget and second-seed runs followed short plans that we wrote and
hashed locally before their results (self-reported timing). Those runs were chosen after earlier drafts' results had been seen, the analyses are
exploratory, several checks were added after those results, and the intervals are pointwise and not adjusted for
multiplicity. The intervals are descriptive problem-bootstrap summaries given the realized pools and
generation streams; we did not establish their calibration under the stopping rule or the shared
streams. Our quantity is a ratio of expected counts (Section~\ref{sec:method}), and the accuracy of a
single benchmark built with one filter run varies around it and need not average to it (in simulation, one fixed split has 1.3--2.5
times the root-mean-square error of the formula-free estimate, typically about 1.6 times). The answer-key screen can only examine never-solved problems with
finished attempts, which are few (Appendix~\ref{app:checks}).

\section{Conclusion}

One failed attempt is weak evidence that a problem is hard for the model that failed it. On our mixed pools at the main
4k--8k token budgets, where most failures are truncations, the reference model's accuracy on
the kept set with fresh attempts, the residual accuracy, is still 15--24\% after one failed attempt, and four to five
failed attempts bring it to about 5\% as point estimates (six to seven at 32k tokens, 16k for one model, with two seeds
pooled; the rise is clear for one of three models). Filtering at a smaller token
budget than the evaluation token budget leaves much more of the kept set solvable: after one failure at 4k tokens, the two thinking models
score 41--45\% at 8k. Because the residual accuracy is the discrete hazard of the pass@$k$ curve, it can be estimated from
stored attempts, and on fresh attempts from a new seed (three models) the formula-free estimates are within 0.006 of
the measured values, though lower at most $n$ for two of them. These failure-count rules apply only to the
reference model and the pools they were estimated on, and are not calibrated guarantees; builders should measure residual accuracy on fresh attempts for their own filter, pool and token budget, and
report it with the benchmark (Section~\ref{sec:recs}).

\bibliographystyle{plainnat}
\bibliography{refs}

\appendix

\section{The formula-free estimate}
\label{app:ustat}

Given $p_i$, the $K$ attempts on problem $i$ are independent Bernoulli($p_i$). Choose $j+n$
distinct attempts uniformly and order them uniformly; the probability that the first $j$ succeed
and the last $n$ fail is $p_i^{\,j}(1-p_i)^n$. Averaging the indicator of this event over all
ordered $(j+n)$-tuples gives an unbiased estimate; the number of tuples with $j$ successes
followed by $n$ failures is $\binom{s_i}{j}\binom{K-s_i}{n}\,j!\,n!$ out of $\binom{K}{j+n}(j+n)!$,
which gives $\hat{u}_{j,n}$. Since the estimate depends on the attempts only through the complete
statistic $s_i$, it is the unique unbiased function of $s_i$, so $\hat{u}_{1,n} = \hat{u}_{0,n} - \hat{u}_{0,n+1}$,
mirroring Eq.~\ref{eq:res}.

\paragraph{Equivalence with replay.} For a random choice of $n$ filter attempts, problem $i$ is
kept with probability $\binom{K-s_i}{n}/\binom{K}{n} = \hat{u}_{0,n}(s_i)$, and if kept, its
$K-n$ held-out attempts contain $s_i$ successes, an accuracy of $s_i/(K-n)$; the product equals
$\hat{u}_{1,n}(s_i)$. So $\hat{\res}(n)$ is the expected held-out accuracy summed over kept problems divided by the
expected number kept, over all splits. Replay that sums held-out accuracy and kept counts over many
random splits before dividing converges to it. Replay that averages each split's accuracy (a mean
of ratios) converges instead to the expected accuracy of one constructed benchmark given the stored
attempts, a slightly different quantity. Computed exactly (independent splits per problem, conditional on
some problem being kept), it is at most 0.0013 lower than $\hat{\res}(n)$ on the mixed pools over all
$n \le K-1$ and at most 0.0054 lower for Olmo-3-7B-Inst (for example 0.098 against 0.101 at $n=4$). Replay on one fixed split is also a ratio estimator, consistent but noisier, and
undefined when nothing is kept.

\section{Sampling, streams, parsing and revisions}
\label{app:streams}

\paragraph{Shared random streams.} In the stored runs every request uses the same seed, so attempt $j$ of every
problem shares a random stream. We find no significant difference in correctness rates across
attempt indices (Cochran's $Q$, $p > 0.06$ for all four models) and one marginal effect on truncation among four
tests ($p = 0.045$). Equal rates do not establish independence. Our estimates and bootstrap intervals
assume problems are independent given their solve rates; the bootstrap resamples problems with their
attempts, so the intervals measure uncertainty over problems given these generation streams, not
variation across seeds or software. As a heuristic sensitivity analysis, leaving out one attempt
index at a time moves $\res(1)$ and $\res(4)$ by at most 0.005 for the three mixed-pool models (0.017
for Olmo-3-7B-Inst at $n=4$). Permuting the attempts within each problem, which removes the alignment of attempt indices across problems (but
leaves every success count, and so every formula-free estimate, unchanged), does not reject the observed leave-one-index-out variation (the jackknife standard error over the left-out attempt
index) in seven of
eight model and $n$ combinations at the 5\% level (two-sided permutation tests, 2,000 permutations);
the observed standard error is smaller than the permutation null's median for R1-Distill-7B at $n=4$ (0.0028
against 0.0057, $p = 0.001$) and borderline larger for Qwen3-4B-Inst at $n=4$ (0.0037 against 0.0024,
$p = 0.07$). The permutation reference treats each problem's attempts as exchangeable independently of other
  problems, a stronger assumption than exchangeable attempt indices, so these departures do not identify which
  assumption fails. As a heuristic sensitivity calculation, adding the jackknife variance to the bootstrap
variance, which partly double counts attempt noise, widens normal-approximation intervals by 4--13\%, except at $n=4$ for
Qwen3-4B-Inst (1.8 times; 0.032--0.049) and Olmo-3-7B-Inst (1.5 times). The new-seed run of
Section~\ref{sec:sim} adds one comparison across seeds and possibly software versions.

\paragraph{Answer parser.} The regular expression that finds the boxes allows one level of braces inside a box, so a box with
deeper nesting is skipped (an earlier box can then count as the last) and a box that directly wraps another returns the
outer content; re-parsing every finished attempt with balanced braces, taking the innermost content of directly nested
boxes, changes the correctness of 12 attempts in four of the additional runs (8 in the thinking-off run, 1 at
temperature 1.0, 2 and 1 in the two Qwen3-4B-Inst 16k runs), no residual accuracy by more than 0.0011 at any $n$ and no rule.

\paragraph{Stopped pool.} For Qwen3-4B-Inst, whose pool length depended on the outcomes (Section~\ref{sec:data}), the estimates are stable across the prefixes we observed once DAPO problems enter: every round prefix of
  900 problems or more gives $\res(1)$ of 0.149--0.153 and $\res(4)$ of 0.040--0.043 (the first 300,
  all MATH-500, and the first 600, about half MATH-500, give 0.253 and 0.171 at $n=1$), and the last round alone 0.158 and 0.041.

\paragraph{Lenient parsing.} The answer parser is a minor source of failures: re-parsing every boxed answer leniently
(stripping units, degree and percent signs and ``$x=$'') turns at most 0.85\% of attempts from
wrong to correct and changes the residual accuracy at $n=1$ by at most 0.011 (Olmo-3-7B-Inst; at
most 0.002 for the others). All eight Olmo-3-7B-Inst attempts that change are on one problem, whose
answer it always gives as a percentage, so one of its 11 never-solved problems is a formatting
artifact; R1-Distill-7B formats the same problem the same way (it is in its 281-problem pool, and its 128-attempt run
shows it, Appendix~\ref{app:checks}).

\paragraph{Revisions and seeds.} Hugging Face revisions: Qwen3-1.7B \texttt{70d244c},
DeepSeek-R1-Distill-Qwen-7B \texttt{916b56a}, Qwen3-4B-Instruct-2507 \texttt{cdbee75},
Olmo-3-7B-Instruct \texttt{6e5971d}; datasets \texttt{HuggingFaceH4/MATH-500} (\texttt{6e4ed1a}),
\texttt{math-ai/aime25} (\texttt{563bb84}), \texttt{MathArena/aime\_2026} (\texttt{d61f486}) and
\texttt{BytedTsinghua-SIA/DAPO-Math-17k} (\texttt{6587709}). The generation scripts did not record
revisions or the vLLM version, so the revisions above are inferred retrospectively and are consistent with, though not proof of, the ones run:
they are the current ones, none of the model repositories changed after the date of its run, and the current dataset revisions reproduce the
problem identifiers and answer keys of our pools exactly. The additional runs in
Sections~\ref{sec:sim}, \ref{sec:design}, \ref{sec:budget} and~\ref{sec:robust} use the same prompt
and record the vLLM version and the model revisions (vLLM 0.33.0, the revisions above, and Olmo-3.1-32B-Instruct \citep{olmo2025olmo3} \texttt{ac0587e}).
In vLLM 0.33, sample $i$ of a request with seed $s$ uses the random stream of seed $s+i$ (its sampler seeds
each sample's generator with the request seed plus the sample index). The new-seed runs
(seed 100000), the 128-attempt runs (seed 200000), and the later long token-budget and Qwen3-4B-Inst new-seed
runs (seeds 300000--600000) therefore use streams disjoint from the stored runs' (0--15), assuming the stored runs used the same seeding. The stored runs of
different models also share streams: the stored Qwen3-1.7B and R1-Distill-7B runs both use seed 0, and their
correctness residuals correlate at the same attempt index (0.040, against $-0.031$ to 0.012 at
shifted indices, mean $-0.003$, standard deviation 0.013), though scoring the other model only on attempts outside the filter indices changes the
cross-model results of Section~\ref{sec:cross} by at most 0.001. The other additional runs use seed 0, so attempt $j$ shares its random stream with
stored attempt $j$; this is intended for the token-budget checks (Section~\ref{sec:budget}), and for the
temperature, thinking and model-card runs (Section~\ref{sec:robust}) it makes their agreement with
the stored run partly shared randomness rather than fully independent evidence. The Olmo-3.1-32B run also uses seed 0,
so its cross-model values share streams with the stored runs in the same way; we did not repeat the out-of-index check
for it.

\section{Simulation, computational cost and fitting details}
\label{app:procsim}

\paragraph{Whole-procedure simulation.} We simulated the whole procedure of Section~\ref{sec:design}: a pilot of the stored size drawn from
the ZIBB fitted to each mixed-pool model (or from the misspecified $G$ of Section~\ref{sec:sim}), $n$ chosen by either rule, and the true
residual accuracy of that $n$ (10,000 pilots per case, 1,000 resamples each; Monte Carlo standard errors at most 0.5
percentage points for the rates quoted). For a 5\% target, the point-estimate rule
chose too few attempts in 27\% and 20\% of the 281-problem pilots (Qwen3-1.7B and R1-Distill-7B shapes), 12\% under the
misspecified $G$ and 3\% of the 2,400-problem pilots (the true residual accuracy at the chosen $n$ was at most 0.055 to 0.085, depending on the case);
the upper-end rule did so in at most 0.7\% of pilots, for these distributions. A new benchmark, built from a fresh pool of the same size rather than from the pilot's candidates, with the chosen $n$ then
had an expected accuracy (the mean solve rate of its kept problems) above 5\% in 28--34\% of the 281-problem cases
under the point rule and 7--8\% under the upper-end rule (4\% and 0.5\% at the larger pilot; same simulation),
because a single kept set's accuracy varies around $\res(n)$; its observed score exceeded 5\% more often, in 36--40\%
and 20--23\% of cases (14\% and 10\% at the larger pilot) with one fresh evaluation attempt per kept problem, and
31--37\% and 12--14\% (6\% and 3\%) with four. A separate run with 10,000 resamples per pilot instead of 1,000 (the rules elsewhere use 200,000; the pilots are identical, the bootstrap and later draws differ) gives every upper-end rate for the 5\% target within 0.8 percentage points, about the Monte Carlo error of the comparison. For a 2\% target and the 281-problem pilots the upper-end rule rarely
chose too few attempts (2--4\% of the pilots where it chose any) but often found none within the pilot's attempts
(11--73\%); with eight attempts per problem (the 2,400-problem pilots) it found none in 99.8\%, and every rule it did
find was too small. The procedure simulation covers only the main token-budget pilot shapes; the long token-budget
upper-end rules of Section~\ref{sec:robust} (32 or 16 attempts per problem) were not simulated.

\paragraph{Computational cost of filtering.} Excluding the pilot, at the point-estimate 5\% rules (4, 5 and 4 attempts), a filter that stops at the first success uses, in
expectation, 1.97, 1.78 and 2.11 attempts per candidate for the three mixed-pool models, and keeps 27\%, 15\% and
31\% of the pool instead of 37\%, 25\% and 42\% under a one-attempt rule. The extra attempts fall on problems that
failed, mostly by truncation, so they are long: in tokens, these filters generate 2.42, 2.42 and 2.63 times the
tokens of a one-attempt filter per candidate. Because they also keep fewer problems, a builder who needs a fixed
number of kept problems generates 3.4, 4.1 and 3.6 times as many tokens per kept problem as with one attempt; at the stricter rules (5, 7 and 4 attempts) the ratios
are 2.8, 3.0 and 2.6 per candidate and 4.1, 5.4 and 3.6 per kept problem. At the long token budgets of Section~\ref{sec:robust}
(rules of 6, 6 and 7 attempts, both seeds pooled) they are 2.7, 2.7 and 2.5 per candidate and 4.9, 5.3 and 5.8 per kept
problem, relative to a one-attempt filter at the same long token budget. Expectations are over random orderings of the stored
attempts.

\paragraph{NPMLE.} EM converges too slowly near $p=0$ to be stopped at a fixed iteration count (after 3,000
iterations it gives 27 for Qwen3-4B-Inst), so we solve the NPMLE with a constrained Newton method
\citep{wang2007cnm} and certify that its log-likelihood is within $10^{-11}$ of the maximum on the
grid.

\paragraph{Extrapolation failure in simulation.} Simulations at each model's data shape confirm the failure mode (100 simulated benchmarks per
case; ZIBB medians with 5th--95th percentiles). When the ZIBB is correct, its median estimate is
within one attempt of the truth for every target, though single benchmarks vary (for example
15 [10, 23] for R1-Distill-7B's 1\% rule of 15), and the bootstrap interval for the number of attempts
covers the truth for the 5\% and 2\% targets in 93--100\% of benchmarks (checked on 60 of them per model, with 150
resamples each, so the Monte Carlo standard error is about 3 percentage points). When the
ZIBB's never-solved share (17\%, 9\% and 15\% of problems) instead has $p \sim U(0, 0.01)$, the 5\%
and 2\% median estimates are still within one attempt, but the 1\% rule is underestimated by three to
five attempts (truth 18, 22 and 20; estimates 15, 17 and 17). With $p \sim U(0, 0.03)$, the 2\%
rule is underestimated by three to four attempts (truth 14, 17 and 13; estimates 11, 13 and 10) and
the 1\% rule badly (truth 60, 71 and 44; estimates 22 [15, 29], 23 [14, 41] and 21 [17, 23]), with
the 95th percentile below the truth.

\paragraph{Hybrid estimate: sensitivity.} The posterior part matters less as the target
shrinks: at the 1\% crossings it supplies 8.9\%, 2.3\% and 15.1\% of the residual-accuracy numerator
(at the 5\% crossings, 38\%, 32\% and 53\%). Replacing the prior by Beta(1,1) or Beta(0.5,0.5)
changes the residual accuracy at the 1\% crossings by at most 0.00024 (at most 0.0024 at the 5\%
crossings) and leaves every rule unchanged; taking the posterior from the NPMLE instead moves the 5\%/2\%/1\% rules to
4/8/13, 5/11/19 and 3/7/15, by at most one attempt.

\section{Long token-budget runs}
\label{app:long}

\paragraph{Plan and timing.} The second long token-budget runs were added after
an earlier draft's results showed that one run per model
left the shift within seed-to-seed noise; their plan was written and hashed about ten minutes after launch and before
any result, and it fixed 2,000 resamples, which we raised to 200,000 common draws because 2,000 left several entries
unstable by one; the cross-seed scoring, the paired bootstrap of the rule rise and the long token-budget computational cost ratios were added
after the results.

\paragraph{Agreement between seeds.} The two seeds agree approximately at moderate $n$: their residual accuracies differ by at most 0.023 at
$n = 1$, 2 and 4, every paired interval including zero, and their 5\% rules by at most one attempt (6 and 7; 6 and 6;
7 and 7, the last at the limit of eight attempts per problem); filtering on one seed and scoring on the other gives
0.058 and 0.068 at $n=4$ for Qwen3-1.7B, 0.064 and 0.077 for R1-Distill-7B and 0.077 and 0.087 for Qwen3-4B-Inst, and at the pooled 5\% rules (6, 6 and 7
attempts) 0.043 and 0.047, 0.034 and 0.049, and 0.041 and 0.053, one of the six above 5\% (2,000 resamples; upper
interval ends 0.052--0.081). In the
tail they agree less (Qwen3-1.7B at $n=15$: 0.019 and 0.036), and a single run's upper-end rule ranges from 9 to beyond
what 16 attempts resolve.

\paragraph{Qwen3-4B-Inst new-seed run and invalid keys.} For Qwen3-4B-Inst a new-seed run at
its 4k main token budget also reproduces the stored one (its residual accuracy is 0.0026--0.0031 lower at every $n$, each paired interval including zero; scoring
the stored kept sets on the new attempts agrees within 0.004). The two keys a separate audit found invalid (Appendix~\ref{app:checks}) and the ``$-2,1$'' key
(Section~\ref{sec:data}) are also in the long token-budget Qwen3-4B-Inst pool; two of its 16k attempts give the corrected
answer to one of the first two, and dropping all three changes the pooled $\res(1)$ by 0.001 and no rule.

\paragraph{The 2\% rule.} The 2\%
rule varies more: 8--13 attempts in the single 16-attempt runs other than the long token-budget ones (8, 8, 8, 11, 13, 10 and 10
for Qwen3-1.7B's stored, new-seed, temperature-1.0, 16k, thinking-off and model-card runs and Olmo-3.1-32B; 11 and 13 for
R1-Distill-7B's), 15 and beyond 15 (Qwen3-1.7B) and 12 and 11 (R1-Distill-7B) in the single long token-budget runs, 8 and 12
with the main token-budget runs pooled, and 17, 11 and 15 at the pooled long token budgets, with upper ends beyond 31, 18 and beyond
15; Qwen3-4B-Inst's eight attempts per run cannot resolve it at either token budget. Near the last observed attempt the
estimate rests on the few problems with one success or none, so rules there move easily between runs.

\section{Additional checks}
\label{app:checks}

\paragraph{Source-stratified bootstrap and split-half check.} Our problem bootstrap lets
the share of each source vary; resampling within sources instead, which fixes the pool's source mix, narrows the
intervals slightly (Qwen3-1.7B at $n=1$: standard error 0.015 instead of 0.017; R1-Distill-7B 0.023 instead of 0.025;
Qwen3-4B-Inst unchanged) and leaves the 5\% rule intervals and upper-end rules unchanged except R1-Distill-7B's ([4, 6] and 6
instead of [4, 7] and 7; 200,000 draws). A split-half check of the fits on the real data agrees: fitted to one random half of each
problem's attempts, the ZIBB matches the formula-free value on the other half to within 0.011 on
average for every model and $n$, while the Beta-binomial is 0.023 too high for R1-Distill-7B at
$n = 2$ and~4 and 0.048 for Olmo-3-7B-Inst at $n=2$ (range over splits $-$0.037 to 0.109). This
check covers only $n$ up to half of $K$, so it tests the fit, not extrapolation; the formula-free
estimate cannot be checked this way, since by symmetry its split-half difference has mean zero.

\paragraph{Freshness of the new-seed attempts.} The new attempts are
fresh: among attempt pairs that finished in both runs, 0.11\% (Qwen3-1.7B) and 0.06\%
(R1-Distill-7B) have the same token count at the same attempt index, about as many as at different
indices (0.06\% and 0.10\%). Between the stored and new-seed Qwen3-4B-Inst runs, identical texts at the
same attempt index (0.16\% of all attempt pairs) are as rare as at shifted indices (0.12--0.20\%).

\paragraph{Simulated smaller token budgets.} Real 4k runs of both models, with the stored runs' settings and seed, match the stored 8k runs
cut at 4k: accuracy 0.389 vs 0.389 (Qwen3-1.7B; 95\% interval for the difference [$-$0.002, 0.002])
and 0.569 vs 0.572 (R1-Distill-7B; [$-$0.013, 0.008]), per-problem accuracy correlation 0.999 and
0.979, and residual accuracy at $n=1$ 0.082 vs 0.085 and 0.151 vs 0.161 (paired intervals for the
differences [$-$0.005, 0.000] and [$-$0.022, 0.003]). Because these intervals are narrowed by the
shared seed (below), we also measured the drift without it: filtering on the real 4k run and
evaluating on the new-seed 8k run (Section~\ref{sec:sim}) gives 0.404 at $n=1$ and 0.316 at $n=4$
for Qwen3-1.7B, against the simulated 0.406 and 0.315, and 0.464 and 0.327 for R1-Distill-7B,
against 0.454 and 0.307, with 95\% intervals for the differences that include zero
([$-$0.018, 0.016], [$-$0.018, 0.019], [$-$0.012, 0.031] and [$-$0.009, 0.048]). A 16k run of Qwen3-1.7B cut at 8k likewise matches the
stored 8k run (accuracy 0.627 vs 0.629, [$-$0.008, 0.005]; residual 0.157 vs 0.161). Because these
runs share the stored runs' seed, many attempts are regenerated exactly (88\%, 36\% and 64\% of the
attempts that finished within the shorter token budget reappear at the same index with identical text),
which shows substantial reproduction under the shared seed for Qwen3-1.7B; for R1-Distill-7B,
with fewer identical attempts, the support is mainly the distributional agreement above.

\paragraph{Threshold rules.} Some builders keep a problem if at most $m$ of $n$ attempts
succeed. Then $P(\text{keep}\mid p) = \sum_{j \le m} \binom{n}{j} p^j (1-p)^{n-j}$, and the
residual accuracy is the ratio of the expectations of $p\,P(\text{keep}\mid p)$ and
$P(\text{keep}\mid p)$, both sums of terms $p^{j'}(1-p)^{n'}$ that the same per-problem
estimates cover for $n+1 \le K$. For threshold rules, keeping problems with at most one success in four attempts gives a residual
accuracy of 0.097, 0.118, 0.087 and 0.147 for the four models; at most one success in eight gives
0.045 and 0.049, and at most two in eight 0.073 and 0.079, for the two models with $K=16$. A single-model, binary-failure analogue of
SimpleQA's rule (SimpleQA requires an incorrect answer, whereas here truncated and unparsable attempts also count as
failures), keeping a problem if at least one of four attempts fails, leaves 0.269, 0.386,
0.254 and 0.509 on our pools while keeping 48\%, 38\%, 54\% and 19\% of them; these are not
estimates for SimpleQA itself, whose questions and models differ.

\paragraph{Greedy filtering.} A greedy filter does not avoid the effect when evaluation samples. Keeping the problems whose greedy
answer is wrong keeps 103 problems for Qwen3-1.7B and 79 for Olmo-3.1-32B, on which the same model's
sampled accuracy is 0.170 [0.122, 0.226] and 0.166 [0.111, 0.226]; 42\% and 46\% of them are solved
at least once in 16 sampled attempts: a greedy filter behaves much like a single failed sampled
attempt (0.161), and unlike the token-budget mismatch it adds little (one model per setting; the Qwen3 model card advises
against greedy decoding in thinking mode, so some greedy failures may be repetition loops). A separate issue is that greedy filtering is not reproducible on
this implementation: rerunning Qwen3-1.7B greedily with the problems in a different batch order
changes correctness on 9.3\% of problems, and the rerun solves 11.7\% of the problems that the first
greedy run fails, in line with reports of numerical nondeterminism in LLM inference
\citep{atil2024nondeterminism,yuan2025nondeterminism}.

\paragraph{The 32B model as a filter.} As a filter and as an evaluated model, Olmo-3.1-32B gives values of the same size as the others (exact over
all filter splits), though at its 4k token budget against the other models' 8k, so these comparisons include part of the
token-budget effect of Section~\ref{sec:budget}. After one failed attempt by Olmo-3.1-32B, R1-Distill-7B scores 0.315 on the kept set
and Qwen3-1.7B 0.137; on Qwen3-1.7B's kept set, Olmo-3.1-32B scores 0.336 at $n=1$ and 0.182 at
$n=4$.

\paragraph{Answer-key screen.} A problem that no attempt solves could have a wrong answer key.
We can screen only never-solved problems with at least four finished, parsable attempts: 1 of 61
(Qwen3-1.7B), 2 of 33 (R1-Distill-7B), 43 of 662 (Qwen3-4B-Inst) and 3 of 11 (Olmo-3-7B-Inst),
since most never-solved problems never finish. Among these, the model gives the same wrong answer
in at least 75\% of its parsed answers on 0, 1, 35 and 1 problems. These are candidates, not
confirmed key errors. Removing them changes the residual accuracy at $n=1$ from 0.150 to 0.155
for Qwen3-4B-Inst (by at most 0.011 for the others), the 5\% rule not at all, and the ZIBB 2\%
rule by one attempt for R1-Distill-7B, Qwen3-4B-Inst and Olmo-3-7B-Inst. The 128-attempt runs of Section~\ref{sec:design}
allow a stronger screen on the rarely solved problems: among them, for problems with at least 10 parsed finished answers, at least half of those answers agree
on one value other than the key for 1 of 86 problems (Qwen3-1.7B), 6 of 51 (R1-Distill-7B, including AIME 2026
problem 30, key 393, answered 243 in 22 of 23 parsed answers) and 9 of 100 (Qwen3-4B-Inst), and on one problem each for
R1-Distill-7B and Qwen3-4B-Inst nearly every finished attempt (and at least three) boxes the key followed by a percent sign, which our
parser scores as wrong (the artifact noted above for Olmo-3-7B-Inst). Dropping all of
these problems changes $\res(1)$ by at most 0.018 (R1-Distill-7B, 0.236 to 0.254) and $\res(4)$ by at most 0.003, leaves
every 5\% rule unchanged and moves R1-Distill-7B's 2\% rule from 11 to 12. A screen flag is not an error: two flagged keys check out by
computation (AIME 2026 problem 30, whose count of 393 an exhaustive enumeration over all $3^7$ cases confirms, and
MATH-500 prealgebra/874, key 116, where the figure's $128^\circ$ is an exterior angle). Conversely, an audit by
computation of the keys of every problem that seven models never solved in a separate 1,073-problem pool drawn from
the same sources found two invalid answer keys of problems that are also in the Qwen3-4B-Inst pool (DAPO-Math-17k items
882397ee and 46e242b0: a key of 2141 for the answer 2414, and a problem whose answer, $3 + 4\sqrt{2}$, is not an integer); at the 4k main token budget no attempt matches either key or the corrected answer, and dropping both,
or correcting the first, changes $\res(1)$ by 0.0003 and no rule (for the long token-budget runs see Appendix~\ref{app:long}).

\paragraph{Duplicates.} The 2,400-problem pool has no exact-text duplicates, but 23 texts appear
twice after keeping only letters and digits (1.9\% of rows; one pair spans the two sources).
Removing the second copies changes the residual accuracy by about 0.001 and leaves the design rule
unchanged.

\paragraph{Truncated attempts treated as missing.} Counting a truncated attempt as a failure is
what a filter does. Treating truncated attempts as missing instead, among problems with at least
$n+1$ finished attempts, gives a residual accuracy at $n=1$ of 0.632, 0.466, 0.302 and 0.435 for
the four models (0.054, 0.094, 0.036 and 0.168 at $n=4$). This is a different estimand, restricted to
finished attempts and to problems with enough of them: how often another finished attempt solves a
problem whose $n$ finished attempts failed. It is not a correction for truncation, which would
require truncation to be unrelated to correctness; we report it only to show that a residual
accuracy remains when only finished attempts count.

\paragraph{Goodness of fit.} Table~\ref{tab:gof} compares observed and expected numbers of
problems by success count. The ZIBB matches the count of never-solved problems by construction
and improves on the Beta-binomial at one success. The better fit is consistent with
misspecification of the Beta-binomial near zero; it does not establish an exact atom at zero. A nominal
Pearson $\chi^2$ test (adjacent success counts pooled until each bin expects at least five problems; three fitted
parameters) does not reject the ZIBB for Qwen3-1.7B, Qwen3-4B-Inst and Olmo-3-7B-Inst ($p = 0.56$, 0.34 and 0.11) and
rejects it for R1-Distill-7B ($p = 0.042$, one of four tests, uncorrected); not rejecting does not validate the fit's
tail, which matters for small targets.

\begin{table}[h]
\centering
\small
\resizebox{\linewidth}{!}{%
\begin{tabular}{lcccccc}
\toprule
Model & $s=0$ & $s=1$ & $s=2$ & $s=K/2$ & $s=K-1$ & $s=K$ \\
\midrule
Qwen3-1.7B ($K=16$)    & 61 / 58 / 61    & 4 / 13 / 7     & 9 / 8 / 6    & 4 / 5 / 5    & 21 / 16 / 19   & 117 / 119 / 117 \\
R1-Distill-7B ($K=16$) & 33 / 29 / 33    & 7 / 10 / 5     & 6 / 7 / 5    & 2 / 5 / 5    & 25 / 19 / 23   & 139 / 142 / 140 \\
Qwen3-4B-Inst ($K=8$)  & 662 / 654 / 662 & 132 / 146 / 121 & 77 / 100 / 93 & 94 / 82 / 85 & 184 / 163 / 178 & 969 / 976 / 971 \\
\bottomrule
\end{tabular}%
}
\caption{Problems by number of successes $s$ out of $K$: observed / Beta-binomial / ZIBB.
Likelihood-ratio test of the ZIBB against the Beta-binomial, with the boundary correction:
$p = 0.011$, $0.003$, $0.003$. For Olmo-3-7B-Inst the zero-inflation term is not significant (LR 0.8, $p = 0.19$).}
\label{tab:gof}
\end{table}

\section{Use of AI tools}
\label{app:ai}
The author used AI coding and writing assistants to help write the analysis code, run consistency checks, and draft
and revise the text. The empirical results are computed by that code from the saved model outputs, and the simulation results from the
stated synthetic distributions; the numbers, quotations and references were checked against those outputs and the
cited sources. 

\end{document}